\PassOptionsToPackage{capitalize}{cleveref}
\AddToHook{package/hyperref/before}{\RequirePackage{mathtools,amsthm,amssymb}}
\documentclass[letterpaper]{pkumelon}
\DeclareFontShape{T1}{bytesans}{b}{n}{<-> s * [1] pkumelon/bytesans}{}
\DeclareFontShape{T1}{bytesans}{b}{sc}{<-> s * [1] pkumelon/bytesans}{}
\DeclareFontShape{T1}{bytesans}{m}{sc}{<-> s * [1] pkumelon/bytesans}{}
\renewcommand{\author}[2][]{%
  \addtolist[#1]{#2}{\authorlist}{\authorformat}{,\hspace{0.72em}}}
\renewcommand{\affiliationformat}[2][]{{\affiliationfont #2}}
\renewcommand{\authorformat}[2][]{%
  \authorfont{\mbox{#2\ifstrempty{#1}{}{$^{#1}$}}}}
\newenvironment{widetable}[1][t]{\begin{table}[#1]}{\end{table}}
\usepackage{enumitem}
\setlist{itemsep=2pt,topsep=3pt}
\titleformat{\paragraph}[runin]{\bffont\sffamily}{}{0pt}{}
\titlespacing*{\paragraph}{0pt}{4pt}{0.6em}
\crefname{assumption}{Assumption}{Assumptions}
\crefname{lemma}{Lemma}{Lemmas}
\crefname{proposition}{Proposition}{Propositions}

\theoremstyle{plain}
\newtheorem{proposition}{Proposition}
\theoremstyle{definition}

\theoremstyle{remark}

\newcommand{\x}{\mathbf{x}}

\newcommand{\KV}{\mathrm{KV}}
\newcommand{\pol}{\pi}                 % read policy pi(s, d)
\newcommand{\ours}{\textsc{StepRelay}}
\newcommand{\withoffset}[1]{\ours{}~($m{=}#1$)}
\newcommand{\once}[1]{\mbox{\textsc{SingleCommit}$_{#1}$}}  % reuse the encoding of prediction j
\newcommand{\noisystep}{\textsc{NoisyStep}}         % read raw^s at step s
\newcommand{\noisycommit}{\textsc{NoisyCommit}}     % reuse raw^0 at every step
\newcommand{\hxs}[1]{\hat{\mathbf{x}}_0^{#1}}  % clean prediction of step s
\newcommand{\Cst}{\mathsf{C}}                  % clean commit of standard decoding
\newcommand{\Ps}[1]{\mathsf{P}^{#1}}           % re-encoded prediction of step s
\newcommand{\raws}[1]{\mathsf{raw}^{#1}}       % in-forward noisy KV of step s
\newcommand{\resulttablestyle}[1]{%
  \rmfamily\footnotesize
  \renewcommand{\textbf}[1]{{\bfseries ##1}}%
  \renewcommand{\arraystretch}{1.14}%
  \setlength{\tabcolsep}{#1}%
  \setlength{\heavyrulewidth}{0.76pt}%
  \setlength{\lightrulewidth}{0.47pt}%
  \setlength{\cmidrulewidth}{0.29pt}}

\hypersetup{
  pdftitle={Causality Lives Between Steps: What Autoregressive Video Diffusion Needs from Its Past},
  pdfauthor={Zekun Zhang, Yixiang Cai, Zhenyi Deng, Tianle Liu, Tianxiang Wang, Zhengyang Huang, Yuxi Liu, Kun Yuan}
}

\DeclareMathSizes{11}{10.95}{8}{6}
\renewcommand{\titlefont}{\raggedright\sffamily\fontsize{17}{19.5}\selectfont}
\renewcommand{\authorfont}{\fontfamily{bytesansmedium}\fontsize{11}{14.2}\selectfont}
\renewcommand{\affiliationfont}{\fontfamily{bytesansmedium}\fontsize{9.5}{12}\selectfont}
\title{Causality Lives Between Steps:\\
  {\fontfamily{bytesansmedium}\fontsize{13.25}{17}\selectfont What Autoregressive Video Diffusion Needs from Its Past}}
\author[*,\ddagger]{Zekun Zhang}
\author[*]{Yixiang Cai}
\author[*]{Zhenyi Deng}
\author{Tianle Liu}
\let\rowone\authorlist
\renewcommand{\authorlist}{}
\author{Tianxiang Wang}
\author{Zhengyang Huang}
\author[\dagger,\ddagger]{Yuxi Liu}
\author[\dagger]{Kun Yuan}
\preto{\authorlist}{\rowone,\\[0.4pt]}
\affiliation{Peking University, Melon Group}
\preto{\authorlist}{\raggedright}
\preto{\affiliationlist}{\raggedright}
\contribution[*]{Equal contribution}
\contribution[\dagger]{Corresponding authors}
\contribution[\ddagger]{Project leaders}
\checkdata[Email]{\email{zhangzekun@std.uestc.edu.cn}, \email{kunyuan@pku.edu.cn}}
\checkdata[Code]{\url{https://github.com/MelonGroup-MM/StepRelay}}
\abstract{Autoregressive video diffusion models typically require each video chunk to be fully denoised before generating the next, limiting their efficiency in real-time applications. While overlapping consecutive chunks offers a natural solution, naive overlap can introduce visible temporal seams, or abrupt changes at chunk boundaries. In this work, we show that the causal constraints of autoregressive video diffusion are finer-grained than commonly assumed. Different denoising steps require different levels of information from the preceding chunk, allowing early steps to proceed with coarse predictions while later steps benefit from progressively refined history. These observations suggest two principles for early reads. The relevant content should have largely settled, and its representation should be legible to the model. Building on these insights, we introduce \ours{}, a training-free framework that pipelines consecutive chunks across GPUs by progressively re-encoding clean predictions. \ours{} achieves a $1.93\times$ denoising speedup while maintaining comparable video quality.
}
\patchcmd{\mymaketitle}{\vskip 3mm}{\vskip 3.7mm}{}{\errmessage{title skip}}
\pretocmd{\abstractlist}{\vskip 1.8mm}{}{\errmessage{summary skip}}

\begin{document}
\maketitle

\section{Introduction}
\label{sec:intro}

Interactive video generators must respond to new actions while keeping pace with playback. Autoregressive video diffusion models generate a few frames at a time, conditioned on the video so far~\citep{causvid,selfforcing}. Distillation has reduced generation to a handful of denoising steps per group of frames, or \emph{chunk}. Yet even with multiple GPUs, each chunk typically waits for the preceding one to finish denoising and be encoded as history.

A natural solution is to denoise consecutive chunks in parallel~\citep{rethinkingstreaming,saf,physisserve}. Some approaches train models to read unfinished history~\citep{rethinkingstreaming,saf}. For a pretrained model accustomed to clean history, reading noisy states can produce a visible jump at the boundary. Yet even the first denoising step predicts what the clean chunk will look like. Must the next chunk wait for that prediction to be final? More precisely, \emph{what information does each denoising step need from the preceding chunk?}

To answer this question, we compare two strategies that start generating the next chunk from the same early prediction of the preceding chunk. One keeps this prediction fixed throughout denoising, while the other progressively refreshes it as the preceding chunk is refined. Despite starting at exactly the same time, the two strategies exhibit markedly different temporal continuity. The former introduces visible \emph{temporal seams} at chunk boundaries, whereas the latter substantially reduces them (\cref{tab:schedules}). \emph{The same early prediction can be useful at the beginning of a chunk yet insufficient by the end.}

\begingroup
\clubpenalty=10000
To understand this phenomenon, we investigate how the dependence on history evolves throughout denoising. We find that early steps can tolerate coarse predictions of the preceding chunk, while later steps benefit from increasingly refined details. Even when the history is updated at every step, directly reusing the key-value states produced during denoising still introduces visible seams. Our first-order analysis relates the change in the final latent to the change in context, the receiving step's sensitivity, and the propagation of the resulting error through later steps. These findings motivate two design principles for early reads. The information a step uses should be sufficiently \emph{settled}, and its representation should be \emph{legible} to the model.\par
\endgroup

Building on these insights, we introduce \ours{}, a training-free framework that exploits step-level causal dependencies to pipeline consecutive chunks through progressive re-encoding of clean predictions. On Wan, four-GPU \ours{} speeds up denoising for 81 frames by $1.93\times$ over single-GPU standard decoding while maintaining comparable video quality (\cref{tab:bench}).

Our contributions are as follows:
\begin{itemize}
  \item \textbf{Characterizing pipeline-induced temporal seams.} We systematically study how pipelining can disrupt temporal continuity in autoregressive video diffusion, develop quantitative metrics to measure their severity, and analyze individual spatial frequency bands to trace their origins.
  \item \textbf{Uncovering step-level causality.} We derive how a change in history propagates to the output. Experiments reveal how its effect varies by step and motivate early reads of \emph{settled} content in a \emph{legible} form.
  \item \textbf{Training-free pipelined generation.} We introduce \ours{}, a training-free framework that translates these principles into an efficient multi-GPU pipeline for pretrained autoregressive video diffusion models.
\end{itemize}

\section{Related Work}
\label{sec:related}

\paragraph{Efficient autoregressive video diffusion.}
The speed of autoregressive video generation depends on how quickly the model denoises each chunk and how soon it can start the next. CausVid and Self Forcing~\citep{causvid,selfforcing} reduce denoising time by distilling bidirectional video models such as Wan~\citep{wan} into few-step causal generators via distribution matching~\citep{dmd,dmd2}. Later work extends this approach to long and interactive videos~\citep{rollingforcing,longlive}. Inference can be accelerated further by reusing features~\citep{teacache}, distributing computation across tokens, patches or network layers~\citep{ulysses,distrifusion,pipefusion,asyncdiff,streamdiffusionv2}, or processing multiple denoising steps concurrently~\citep{paradigms,streamdiffusion}. For a decoder that conditions on completed chunks, these gains still leave a serial dependency. Overlapping chunks requires deciding what the next chunk can read before its predecessor is complete.

\paragraph{Pipelined video diffusion.}
Training with different noise levels across frames allows later frames to attend to earlier ones that are still noisy~\citep{diffusionforcing,rollingdiffusion,magi1,skyreelsv2}. FIFO-Diffusion~\citep{fifo} applies a diagonal denoising schedule without retraining and uses latent partitioning and lookahead to reduce the mismatch between training and inference. In chunk-based generation, the choice of history can vary at each denoising step. \citet{rethinkingstreaming} formalizes which state of each earlier chunk a step reads and compares clean, same-level and progressive history. One policy reuses the keys and values produced at the same denoising stage of earlier chunks. Self-Aligned Forcing~\citep{saf} uses this policy during training and PhysisServe~\citep{physisserve} implements it at inference. FlashForward~\citep{flashforward} supplements this noisy history with sparse clean anchors. We ask when a model trained on clean history can use an early prediction without retraining. With the weights fixed, we change one read at a time to test how far the preceding chunk must progress for each receiving step. We also compare reusing noisy keys and values with re-encoding clean predictions (\cref{sec:causes}).

\paragraph{Temporal continuity and spectral analysis.}
A temporal seam can reflect a shift in scene layout or a sudden change in texture. Prior work measures perceptual distance across chunk boundaries~\citep{pathwisecorrection} or compares pixel changes across and within chunks, using real video as a reference~\citep{boundaryexcess}. Spectral analyses of diffusion show that coarse structure and fine detail emerge at different stages of denoising~\citep{heatdissipation,spectralar,fourierperspective}. We connect these observations by measuring the excess seam ratio in each spatial frequency band relative to standard decoding. We can then test how the frequency content of a seam depends jointly on the stage that supplies the prediction and the step that reads it (\cref{sec:dependency}).

\section{Preliminaries}
\label{sec:prelim}
\label{sec:prelim-ar}

\paragraph{Chunk-wise denoising.}
Autoregressive video diffusion models~\citep{causvid,selfforcing} generate a sequence of chunks, each containing a few latent frames. Chunk $k$ receives information from earlier chunks only through their key-value cache $\mathcal{K}_{<k}$. At each denoising step $s=0,\dots,S{-}1$, the model predicts the clean chunk from its noisy latent $\x_{t_s}$ at noise level $t_s$. The sampler maps each intermediate prediction to the input of the next step:
\begin{equation}
\hxs{s}=f_\theta\!\left(\x_{t_s},t_s\mid\mathcal{K}_{<k}\right),\qquad
\x_{t_{s+1}}=(1-t_{s+1})\,\hxs{s}+t_{s+1}\,\boldsymbol{\epsilon}_s,
\label{eq:denoise}
\end{equation}
where $t_s$ decreases from $t_0=1$. We use $S{=}4$ steps with noise levels $1,0.94,0.83,0.63$ and take the final prediction $\hxs{S-1}$ as the output. Unless otherwise stated, we re-noise each intermediate prediction with fresh Gaussian noise $\boldsymbol{\epsilon}_s\sim\mathcal{N}(0,I)$~\citep{dmd2,causvid}. The deterministic sampler in \cref{tab:ode} reuses the predicted noise, yielding an Euler step of the probability-flow ODE~\citep{scoresde,flowmatching}. With fresh noise, all information passed from step $s$ to the next is contained in the clean prediction $\hxs{s}$.

\paragraph{Key-value caching.}
Each attention layer computes keys and values for the current chunk and attends to those cached for earlier chunks. Let $\KV_t(\x)$ denote the keys and values computed in a forward pass on latent $\x$ at noise level $t$. For chunk $k$, we distinguish two kinds of key-value states:
\begin{equation}
\raws{s}=\KV_{t_s}\!\left(\x_{t_s}\right),\qquad \Cst=\KV_{0}\!\left(\hxs{S-1}\right).
\label{eq:kv-states}
\end{equation}
The \textbf{noisy key-values} $\raws{s}$ encode the input $\x_{t_s}$ to step $s$. They are available directly from the denoising pass, but standard decoding discards them. To obtain the \textbf{clean key-values} $\Cst$, the model runs one additional forward pass on the final prediction at noise level zero and stores the resulting keys and values in the cache~\citep{causvid,selfforcing}. We call this operation the \emph{commit}. The model learns to condition on these clean key-values during training.

In standard decoding, chunk $k{+}1$ reads only $\Cst$ from chunk $k$. It must therefore wait for $S$ denoising steps and one commit, or five forward passes when $S{=}4$~(\cref{fig:timeline}a).

\par
\ifdim\dimexpr\pagegoal-\pagetotal\relax<6\baselineskip\newpage\fi
\section{Causality Lives Between Denoising Steps}
\label{sec:dependency}

\begin{figure}[t]
\centering
\includegraphics[width=0.94\linewidth]{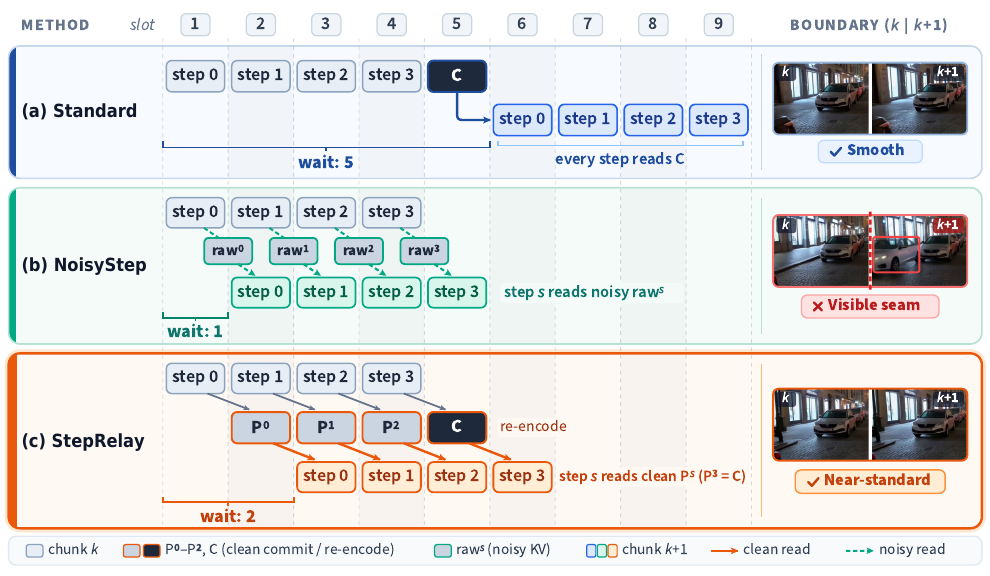}
\caption{History reads and start intervals $w$ for consecutive chunks. In (c), each step reads the re-encoded clean prediction from the corresponding step of the preceding chunk (\cref{sec:schedule}).}
\label{fig:timeline}
\end{figure}

In autoregressive video generation, information flows from earlier chunks to later ones. Standard decoding waits for each chunk to finish before starting the next (\cref{fig:timeline}a). \emph{But does causality require sequential execution at the chunk level? If adjacent chunks can be denoised in parallel, why do some parallel methods disrupt temporal continuity?}

To answer these questions, we examine two aspects of each history read.

\begingroup
\setlength{\parskip}{2pt}
\textbf{Settled.} Has the information this step needs stabilized in the preceding chunk?

\textbf{Legible.} Is that information in a form the model learned to use as history?\par
\endgroup

\subsection{Temporal seams in pipelined decoding}
\label{sec:seam}

Previous methods accelerate autoregressive video generation by denoising adjacent chunks in parallel~\citep{physisserve,rethinkingstreaming,saf}. The challenge is to supply chunk $k{+}1$ with history before chunk $k$ has produced its final cache $\Cst$.

A natural choice is to reuse the noisy keys and values that standard decoding discards (\cref{eq:kv-states}). At step $s$, chunk $k{+}1$ can read $\raws{s}$ from the same step of chunk $k$. We call this schedule \noisystep{} (\cref{fig:timeline}b). It lets chunk $k{+}1$ start after just one forward pass, as chunk $k$ begins its second step. To test whether updating history matters, we use \noisycommit{} as a control. It starts just as early but reuses the first step's keys and values $\raws{0}$ throughout denoising.

\begin{figure}[t]
\centering
\includegraphics[width=0.71\linewidth]{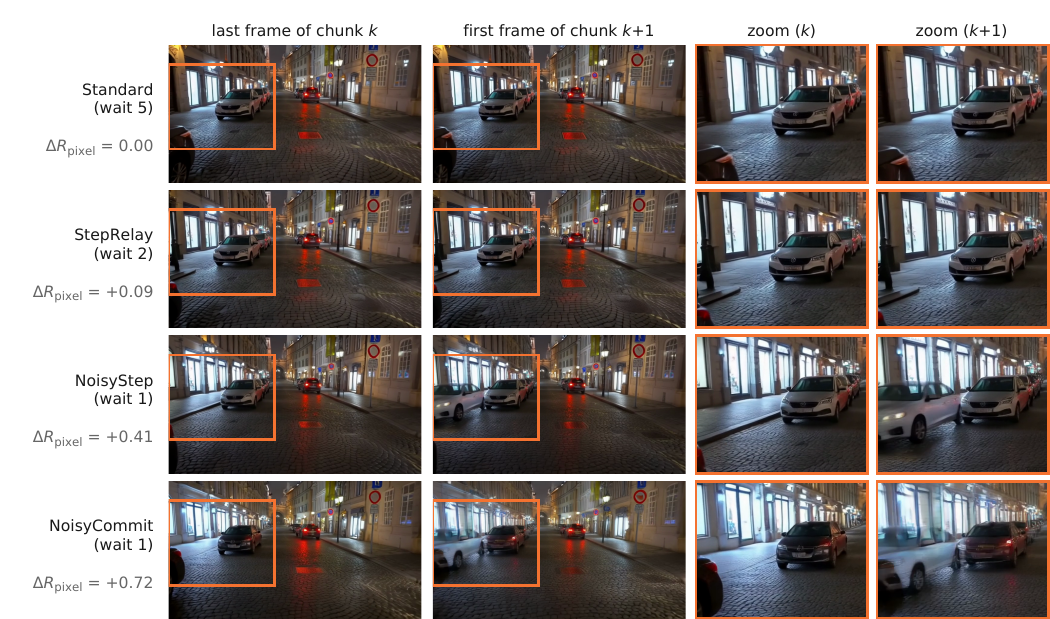}
\caption{Compare frames within each row. The insets show the seam under \noisystep{}. We report the pixel-space excess seam ratio $\Delta R_{\mathrm{pixel}}$ at this boundary (\cref{app:eval,app:additional-results}).}
\label{fig:seam}
\end{figure}

Although \noisystep{} updates history at every step, we observe abrupt changes at chunk boundaries when we apply it directly to models trained on clean history. We call these discontinuities \emph{temporal seams}. In \cref{fig:seam}, a white car appears beside a parked car as the next chunk begins.

\emph{Are seams an inevitable cost of starting early, or do they depend on what the next chunk reads?} The keys and values $\raws{j}$ encode the noisy \emph{input} to step $j$. Its \emph{output} is a clean prediction. To use this prediction as history, we apply the same zero-noise commit that standard decoding uses for a finished chunk.
\begin{equation}
\Ps{j}=\KV_{0}\!\left(\hxs{j}\right),\qquad \Ps{S-1}=\Cst.
\label{eq:ps}
\end{equation}
The next chunk can reuse a single encoding $\Ps{j}$ throughout denoising (\once{j}) or refresh its history as the preceding chunk refines its prediction (\cref{fig:timeline}c). To isolate the effect of these updates, we start both schedules after two forward passes with the same first read $\Ps{0}$. At each later step $s$, \once{0} keeps reading $\Ps{0}$, while the second schedule reads $\Ps{s}$.

\paragraph{Excess seam ratio.}
Common video metrics can miss seams because they pool transitions across and within chunks. Following \citet{boundaryexcess}, we normalize changes across boundaries ($\mathcal{B}$) by those within chunks ($\mathcal{I}$). To avoid jumps introduced by video decoding, we use latent differences $\mathbf{d}_i=\mathbf{z}_{i+1}-\mathbf{z}_i$. We define the seam ratio $R$ and its excess $\Delta R$ as
\begin{equation}
R=\frac{\operatorname{mean}_{i\in\mathcal{B}}\lVert\mathbf{d}_i\rVert_1}{\operatorname{mean}_{i\in\mathcal{I}}\lVert\mathbf{d}_i\rVert_1},
\qquad \Delta R=R-R_{\text{standard}}.
\label{eq:seam}
\end{equation}
Even standard decoding can yield $R>1$. To isolate the effect of scheduling, we replace the real-video reference with standard decoding on the same model and clip, matching all noise draws.

\subsection{What does each denoising step need from its past?}
\label{sec:causes}
\label{sec:steplevel}
\label{sec:legible}

\paragraph{A Theory of Step-Level Causality.}
We derive how each history read affects the final latent and study when different frequencies settle in a linear-Gaussian model (\cref{app:theory}). Let $\pol(s)$ be the history read at step $s$ and $\boldsymbol{\delta}_s=\pol(s)-\Cst$.

% Keep the proposition anchor with its statement and display.
\par\ifdim\dimexpr\pagegoal-\pagetotal\relax<6\baselineskip\newpage\fi
% Keep the intervention plot by its setup and the two principles by their evidence.
\begingroup
\setlength{\intextsep}{8pt plus 1pt minus 1pt}
\setlength{\textfloatsep}{10pt plus 1pt minus 1pt}
\setlength{\abovedisplayskip}{6pt plus 1pt minus 1pt}
\setlength{\belowdisplayskip}{6pt plus 1pt minus 1pt}
\begin{proposition}[Effect of a change in history]
\label{prop:cost}
Fix all earlier chunks and noise draws. Under local smoothness (Assumption~\ref{as:smooth}), the first-order change in the final latent of chunk $k{+}1$ is
\begin{equation}
\mathbf{D}_{\pol}^{(1)}=\sum_{s=0}^{S-1}
  \underbrace{\mathbf{T}_s}_{\text{propagation}}\,
  \underbrace{\mathbf{J}_s}_{\text{step sensitivity}}\,
  \underbrace{\boldsymbol{\delta}_s}_{\text{context gap}}.
\label{eq:cost}
\end{equation}
\end{proposition}

If we change only the read at step $s$ to $\Ps{j}$, \cref{prop:cost} gives $\mathbf{T}_s\mathbf{J}_s(\Ps{j}-\Cst)$. Fixing $j$ holds the context gap constant. Both the sensitivity $\mathbf{J}_s$ and the propagation $\mathbf{T}_s$ can still vary with $s$. At the last step, $\mathbf{T}_{S-1}=\mathbf{I}$, so the response reaches the output directly (\cref{prop:decomp}).

\begin{samepage}
In the linear-Gaussian model the decomposition is exact, and later steps can attenuate the perturbation (\cref{prop:lg}). In a two-mode model they can amplify it (\cref{prop:lockin}). To test continuity directly, we fix the prediction and vary the receiving step. We use the \emph{band-wise excess seam ratio} $\Delta R_b$ (\cref{eq:seam-band}) to distinguish layout shifts from changes in texture.\par\end{samepage}

\begin{figure}[!htb]
\centering
\includegraphics[width=0.84\linewidth]{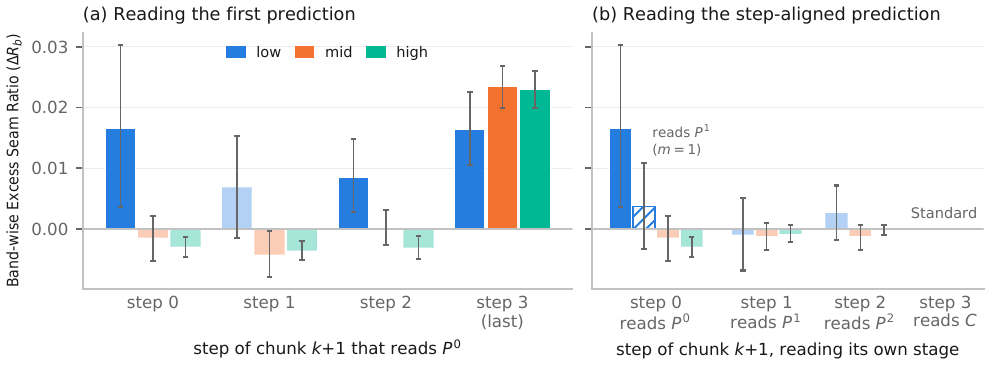}
\caption{We replace only the read at step $s$ with (a)~$\Ps{0}$ or (b)~$\Ps{s}$. Hatching marks $\Ps{1}$ at step 0. Light bars show no significant increase after correction. Error bars show 95\% bootstrap intervals (\cref{app:eval}).}
\label{fig:staircase}
\end{figure}

When the last step reads $\Ps{0}$, seams grow significantly in every band. The same read at earlier steps produces no significant increase in the middle or high band (\cref{fig:staircase}a). With matched reads $\Ps{s}$, only the first step shows a significant increase, confined to low frequencies. The mean increase at step 0 is smaller with $\Ps{1}$ (\cref{fig:staircase}b).

\setlength{\intextsep}{8pt plus 1pt minus 1pt}
\paragraph{Settled.}
With fixed conditioning and fresh re-noising, the clean prediction retains all information from a chunk's past needed for its own future (\cref{prop:suff}). What the next chunk can use depends on how much that prediction still changes. Low frequencies stabilize earlier (\cref{fig:bands}a), consistent with the flow map under a power-law spectrum (\cref{prop:lg}(c)).

\begin{figure}[!ht]
\centering
\begin{subfigure}[t]{0.49\linewidth}
\centering
\includegraphics[width=\linewidth]{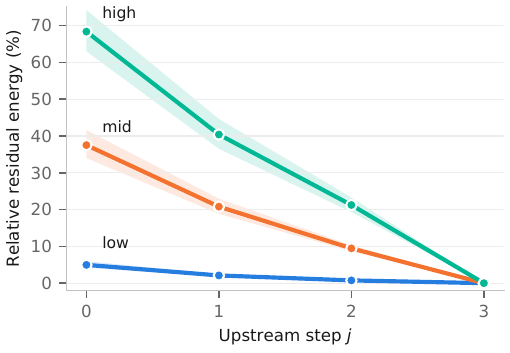}
\caption{How much of the prediction still changes?}
\end{subfigure}\hfill
\begin{subfigure}[t]{0.49\linewidth}
\centering
\includegraphics[width=\linewidth]{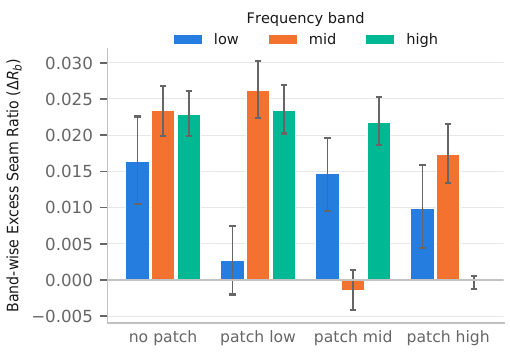}
\caption{Which details affect the seam at the last step?}
\end{subfigure}
\caption{Low frequencies settle first. (a)~Relative residual energy $\rho_b(j)$ as a percentage. (b)~Effect of restoring a single band. Error bars show 95\% bootstrap intervals (\cref{eq:undecided,eq:patch}).}
\label{fig:bands}
\end{figure}

\begin{samepage}
Replacing one band of the first prediction with its final value removes most of the excess seam in that band at the last step (\cref{fig:bands}b). Restoring high frequencies also reduces the excess in both lower bands, indicating cross-band effects in the encoder or the final step (\cref{prop:band}).\par\end{samepage}

% Longer waits are reported separately in the appendix.
\newcommand{\scheduleTable}{%
\begin{tabular*}{\linewidth}{@{\extracolsep{\fill}}lccccccc@{}}
\toprule
 & \multicolumn{4}{c}{State read at step $s$} & & & \\
\cmidrule(lr){2-5}
Schedule & 0 & 1 & 2 & 3 & Wait & $\Delta R$ & $\Delta R_{\mathrm{low}}$ \\
\midrule
Standard & $\Cst$ & $\Cst$ & $\Cst$ & $\Cst$ & 5 & -- & -- \\
\addlinespace[2pt]
\noisycommit{} & $\raws{0}$ & $\raws{0}$ & $\raws{0}$ & $\raws{0}$ & 1 & +0.113 & +0.181 \\
\noisystep{} & $\raws{0}$ & $\raws{1}$ & $\raws{2}$ & $\raws{3}$ & 1 & +0.028 & +0.101 \\
\addlinespace[2pt]
Shifted noisy$^\dagger$ & $\raws{1}$ & $\raws{2}$ & $\raws{3}$ & $\Cst$ & 2 & +0.022 & +0.070 \\
\once{0} & $\Ps{0}$ & $\Ps{0}$ & $\Ps{0}$ & $\Ps{0}$ & 2 & +0.029 & +0.038 \\
\ours{} & $\Ps{0}$ & $\Ps{1}$ & $\Ps{2}$ & $\Cst$ & 2 & \textbf{+0.003} & \textbf{+0.020} \\
\bottomrule
\end{tabular*}}

\paragraph{Legible.}
Re-encoding gives the model the clean history format it learned to read. Could waiting one extra pass alone explain the gain over \noisystep{}? We fix the wait at two passes and the last read at $\Cst$. At earlier steps, we compare $\Ps{s}$ with $\raws{s+1}$ from the next pass after re-noising $\hxs{s}$ (shifted noisy). Clean encodings reduce both overall and low-frequency excess (\cref{tab:schedules,tab:refresh}).

\begin{table}[!ht]
\centering
\begingroup
\resulttablestyle{6pt}
\scheduleTable
\endgroup
\caption{Wait counts forward passes between chunk starts. Bold marks the lowest excess seam ratio in each column. $^\dagger$The paired \ours{} result for this control appears in \cref{tab:refresh}.}
\label{tab:schedules}
\end{table}

With clean history, refreshing only the last read removes most of the excess from freezing $\Ps{0}$. Refreshing at every step further reduces low-frequency excess, with no clear overall difference (\cref{tab:refresh}).

\FloatBarrier
\endgroup
\par\ifdim\dimexpr\pagegoal-\pagetotal\relax<6\baselineskip\newpage\fi
\subsection{Pipelining consecutive chunks with \ours{}}
\label{sec:schedule}

The default \ours{} schedule follows a simple rule. \emph{At each step, read the latest clean prediction that can be re-encoded in time.} In the linear-Gaussian flow model, the mean squared output error from a single read at a fixed step $s$ is proportional to the relative residual energy $\rho(j)$, which falls as the preceding chunk refines its prediction (\cref{prop:lg}(b,c)).

\emph{Which prediction is ready in time?} Chunk $k$ takes $j+1$ forward passes to produce prediction $j$ and one more to encode it. When chunk $k{+}1$ starts after two passes, its step $s$ reads at $s+2$. An encoding $\Ps{j}$ can be used only if $j+2\le s+2$, or $j\le s$. The latest available encoding is therefore $\Ps{s}$ (\cref{fig:timeline}c). Under this default schedule, the first step reads $\Ps{0}$ and the last reads $\Cst$ as soon as it is ready. For $s<S-1$, the relative error bound in the flow model is small when the next step has very high or low signal-to-noise ratio (\cref{prop:aligned}).

An offset $m$ lets us wait for $\Ps{m}$ before starting. Steps $s<m$ reuse $\Ps{m}$, giving
\begin{equation}
\pol_{\ours}(s)=\Ps{\max(s,m)},\qquad 0\le s,m\le S-1.
\label{eq:ours}
\end{equation}
We use $m=0$ by default (\cref{sec:exp-ablation}) and the latest available encoding for older chunks.

\paragraph{Pipelined execution.}
Each worker runs one step and forwards the noisy latent before re-encoding its prediction. The last encoding is the standard commit, leaving $S{-}1$ extra passes per chunk. With equal pass times and negligible communication, all reads are ready for a start interval $w$ exactly when
\begin{equation}
\max(s,m)+2\le w+s\quad\text{for all }s
\qquad\Longleftrightarrow\qquad w\ge m+2.
\label{eq:wait}
\end{equation}
\ours{} yields a lower mean $\Delta R$ than every tested \once{j} schedule, even those with longer waits (\cref{fig:main}). Together with the single-read results (\cref{fig:staircase}), this suggests that \emph{causal dependencies link individual denoising steps across chunks}. The next chunk can start while details needed by its later steps are still evolving.

\par
\ifdim\dimexpr\pagegoal-\pagetotal\relax<8\baselineskip\newpage\fi
\section{Experiments}
\label{sec:experiments}

We evaluate how much \ours{} accelerates denoising on Wan and whether it preserves temporal continuity across models.

\subsection{Experimental Setup}
\label{sec:setup}

\paragraph{Models.}
Our main model is a four-step autoregressive variant of Wan2.2-TI2V-5B~\citep{wan} with re-noising~\citep{causvid,selfforcing}. Given an initial frame, a prompt and a camera path, it generates $480\times864$ video at 16\,fps in chunks of three latent frames. We also evaluate minWM Hunyuan~1.5 Action2V~\citep{minwm} and SolarWM-H3~\citep{solarwm} with the same four-step schedules. We vary the sampler on Wan and Hunyuan~1.5 (\cref{tab:ode,app:hy}).

\paragraph{Baselines.}
We keep each model's weights fixed and compare both early schedules with standard decoding. \noisystep{} reuses noisy keys and values at matching steps. \ours{} re-encodes clean predictions with $m=0$ by default (\cref{eq:ours}). On Wan, we also test sequence parallelism (SP)~\citep{ulysses} and AsyncDiff~\citep{asyncdiff} with two or four layer groups.

\paragraph{Benchmarks and metrics.}
On Wan, we measure $\Delta R$ on 32 held-out clips with four seeds each (\cref{sec:seam}) and video quality on 355 VBench-I2V pairs~\citep{vbench,vbenchpp}. For Hunyuan~1.5 and SolarWM-H3, we use the same subset of VBench-I2V image-prompt pairs (\cref{app:transfer}). On Wan, we also evaluate camera adherence and Fréchet Video Distance (FVD) on 1,000 RealEstate10K clips~\citep{re10k}. We use StyleGAN-V for FVD in \cref{tab:bench} and report VideoGPT FVD and the remaining VBench-I2V dimensions in \cref{app:quality}.

\paragraph{Efficiency.}
For \cref{tab:bench,tab:offset}, we time Wan denoising on H800 GPUs at batch size one, including communication but excluding text encoding and VAE decoding. To isolate scheduling gains, we disable host-side indexing and cross-layer caching for all decoders (\cref{app:impl}). \Cref{tab:profile} shows how engineering optimizations can further accelerate \ours{}.

\par\ifdim\dimexpr\pagegoal-\pagetotal\relax<8\baselineskip\newpage\fi
\subsection{Main Results}
\label{sec:exp-pipeline}
\label{sec:exp-ablation}
\label{sec:general}

\newcommand{\benchmarkcell}[1]{\textbf{#1}}
\newcommand{\vbenchheaders}{\shortstack{I2V\\subj.} & \shortstack{I2V\\bg.} & \shortstack{Subj.\\cons.} & Smooth. & Aesth. & Imaging}

\begin{widetable}[!htb]
\centering
\begingroup
\resulttablestyle{1.75pt}
\resizebox{\linewidth}{!}{%
\begin{tabular}{@{}lc cccccc ccc cccc@{}}
\toprule
& & \multicolumn{6}{c}{VBench-I2V $\uparrow$} & \multicolumn{3}{c}{RealEstate10K $\downarrow$} & \multicolumn{4}{c}{Denoising} \\
\cmidrule(lr){3-8}\cmidrule(lr){9-11}\cmidrule(l){12-15}
Decoder & $\Delta R$ & \vbenchheaders & TransErr & CamMC & FVD & GPUs & \mbox{\scriptsize Latency\,(s)\,$\downarrow$} & Speedup & \shortstack{Chunk\\(ms)} \\
\midrule
Standard & -- & 0.899 & 0.966 & 0.802 & 0.962 & 0.538 & 62.1 & 1.659 & 1.941 & 43.1 & 1 & 3.78 & 1.00\texttimes & 548 \\
Standard (SP) & -- & \multicolumn{9}{c}{Same outputs as standard decoding} & 4 & 4.12 & 0.93\texttimes & 588 \\
\addlinespace[2pt]
AsyncDiff ($N{=}2$) & -- & 0.739 & 0.806 & 0.549 & 0.876 & 0.374 & 55.8 & 12.115 & 14.093 & 6494.5 & 2 & 2.89 & 1.33\texttimes & 417 \\
AsyncDiff ($N{=}4$) & -- & 0.717 & 0.769 & 0.539 & 0.864 & 0.383 & 54.3 & 15.885 & 18.394 & 9901.2 & 4 & 2.31 & 1.64\texttimes & 335 \\
\noisystep{} & +0.028 & 0.881 & 0.964 & 0.803 & 0.959 & 0.534 & 62.2 & 2.357 & 2.449 & 48.0 & 4 & \benchmarkcell{1.15} & \benchmarkcell{3.30\texttimes} & \benchmarkcell{121} \\
\addlinespace[2pt]
\ours{} & \benchmarkcell{+0.003} & \benchmarkcell{0.888} & \benchmarkcell{0.966} & \benchmarkcell{0.808} & \benchmarkcell{0.960} & \benchmarkcell{0.542} & \benchmarkcell{62.6} & \benchmarkcell{1.594} & \benchmarkcell{1.826} & \benchmarkcell{38.3} & 4 & 1.97 & 1.93\texttimes & 238 \\
\bottomrule
\end{tabular}}
\endgroup
\caption{Quality and latency for 81 frames. Latency covers all seven chunks. Chunk denotes the steady-state output interval. Timing entries are medians over eight clips. We compute speedups per clip relative to single-GPU Standard. Bold marks the best results excluding both Standard rows. We did not measure $\Delta R$ for AsyncDiff.}
\label{tab:bench}
\end{widetable}

\paragraph{Quality and speed.}
On four GPUs, \ours{} nearly halves denoising time with a seam ratio close to standard decoding (\cref{tab:bench}). Subject consistency improves slightly, with a small drop in fidelity to the input subject. The faster \noisystep{} achieves similar motion smoothness, yet its higher $\Delta R$ captures the pronounced seams visible in \cref{fig:seam}. On RealEstate10K, \ours{} lowers both camera errors and FVD, while AsyncDiff raises them.

\begin{figure}[!htb]
\centering
\includegraphics[width=0.82\linewidth]{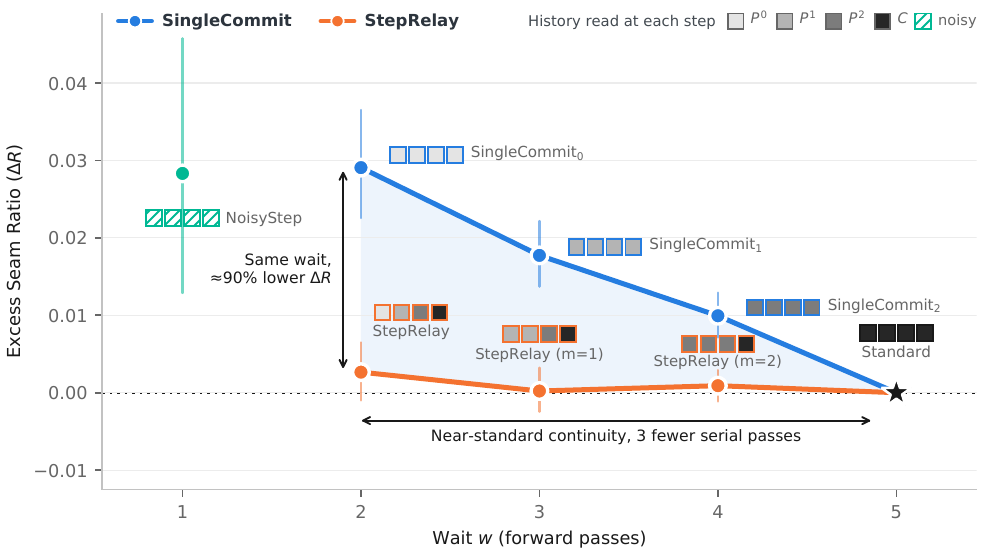}
\caption{Refreshing history reduces seams even at shorter waits. Squares show the states read at steps 0--3 from left to right. Error bars show 95\% bootstrap intervals (\cref{app:eval}).}
\label{fig:main}
\end{figure}

\paragraph{Refreshing history.}
For the same initial wait, refreshing history reduces seams relative to freezing it (\cref{fig:main}). Freezing a later prediction still leaves stronger seams, even after twice the wait. Delaying the first read further reduces low-frequency seams but lengthens the output interval (\cref{tab:offset}). On Hunyuan~1.5 ODE, refreshing lowers $\Delta R_b$ relative to freezing in all three bands with both Euler sampling and re-noising (\cref{tab:hy-bands}).

\FloatBarrier
\par\ifdim\dimexpr\pagegoal-\pagetotal\relax<12\baselineskip\newpage\fi
\paragraph{Cross-model results.}
Compared with \noisystep{}, \ours{} reduces mean $\Delta R$ and better preserves the input subject and background on Hunyuan~1.5 DMD and SolarWM-H3 (\cref{tab:cross-model-vbench}). On SolarWM-H3, motion smoothness slightly favors \noisystep{}, yet \ours{} lowers the seam ratio on every paired input. A significant excess over standard decoding remains on this model (\cref{app:transfer}).

\begin{widetable}[!htb]
\centering
\begingroup
\resulttablestyle{7pt}
\begin{tabular*}{\linewidth}{@{\extracolsep{\fill}}llccccccc@{}}
\toprule
& & & \multicolumn{6}{c}{VBench-I2V $\uparrow$} \\
\cmidrule(lr){4-9}
Model & Decoder & $\Delta R$ & \vbenchheaders \\
\midrule
SolarWM-H3 & Standard & -- & 0.964 & 0.986 & 0.920 & 0.9749 & 0.613 & 69.1 \\
 & \noisystep{} & +0.153 & 0.937 & 0.972 & 0.909 & \benchmarkcell{0.9749} & 0.609 & 68.9 \\
 & \ours{} & \benchmarkcell{+0.022} & \benchmarkcell{0.959} & \benchmarkcell{0.985} & \benchmarkcell{0.917} & 0.9746 & \benchmarkcell{0.613} & \benchmarkcell{69.4} \\
\midrule
minWM Hunyuan~1.5 DMD & Standard & -- & 0.970 & 0.985 & 0.921 & 0.9842 & 0.619 & 67.3 \\
 & \noisystep{} & +0.119 & 0.925 & 0.958 & 0.890 & 0.9826 & 0.578 & 64.8 \\
 & \ours{} & \benchmarkcell{+0.007} & \benchmarkcell{0.968} & \benchmarkcell{0.985} & \benchmarkcell{0.924} & \benchmarkcell{0.9846} & \benchmarkcell{0.622} & \benchmarkcell{67.2} \\
\bottomrule
\end{tabular*}
\endgroup
\caption{Cross-model results using VBench-I2V prompts. Bold marks the better early schedule per metric. \Cref{app:transfer} reports paired comparisons.}
\label{tab:cross-model-vbench}
\end{widetable}

\FloatBarrier
\par\ifdim\dimexpr\pagegoal-\pagetotal\relax<6\baselineskip\newpage\fi

\section{Discussion and Limitations}
\label{sec:discussion}

\paragraph{Scheduling beyond \ours{}.}
Our central finding is that causal dependencies link individual denoising steps across chunks. A chunk can begin while details needed by its later steps are still evolving in the preceding chunk. \ours{} is one schedule that exploits this structure. More generally, we propose scheduling each read for the earliest point at which the required content has \emph{settled} and its representation is \emph{legible} to the model. In principle, inference engines can implement such schedules without retraining the model and combine them with optimizations such as sequence parallelism.

\paragraph{Plug-and-play inference or post-training?}
Directly reusing noisy keys and values from the same denoising step lets \noisystep{} start the next chunk one forward pass earlier than \ours{}. On models trained with clean history, this shortcut can introduce visible seams and reduce fidelity to the input image (\cref{fig:seam,tab:bench,tab:cross-model-vbench}). Post-training a model to read noisy history~\citep{saf} could mitigate these losses while preserving the shorter wait. Differences in how architectures encode intermediate states may require adapting the training procedure to each model. A training-free schedule is attractive when deploying many models, while a tight latency budget on a fixed architecture may justify tailored post-training.

\paragraph{Limitations.}
We have tested our theoretical predictions and design principles only on models whose sole output is video. Whether these findings extend to other forms of autoregressive diffusion remains open. In world action models (WAMs) that jointly generate video and actions, for example, it is unclear whether both outputs need the same information from the past at a given denoising step.

\section{Conclusion}
\label{sec:conclusion}

Different denoising steps rely on different information from the preceding chunk. An early prediction can serve the first step yet introduce seams if later steps keep reusing it. \ours{} refreshes the history available to each step by re-encoding successive clean predictions. Across three pretrained models, this training-free schedule lowers the mean excess seam ratio relative to \noisystep{}. On Wan, it nearly halves denoising time.

\clearpage
\begingroup
\small
\bibliographystyle{icml2026}
\bibliography{refs}
\endgroup

\clearpage
\appendix
{\noindent\color{pkuaimblue}\sffamily\bfseries\fontsize{16}{19}\selectfont Appendix\par}
\begingroup
\setstretch{1.0}\captionsetup[table]{singlelinecheck=false,skip=4pt}
\setlength{\intextsep}{9pt plus 1pt minus 1pt}
\setlength{\textfloatsep}{12pt plus 2pt minus 2pt}
\setlength{\floatsep}{10pt plus 2pt minus 2pt}
\setlength{\parskip}{4pt plus 1pt minus 1pt}
\setlength{\abovedisplayskip}{6pt plus 2pt minus 2pt}
\setlength{\belowdisplayskip}{6pt plus 2pt minus 2pt}

\newcommand{\appstar}{\makebox[0pt][l]{\textsuperscript{*}}}
\newcommand{\appminus}{\ensuremath{-}}

\section{Implementation and Evaluation}\label{app:methods}
\subsection{Implementation details}\label{app:impl}

\paragraph{Pipelines.}
In the Wan timing experiments (\cref{tab:bench}), \ours{} assigns one GPU per step, updates only affected KV slots and skips intermediate re-encodings of the last chunk. \noisystep{} uses PhysisServe's StageEqual scheduler and asynchronous transfers~\citep{physisserve} (\texttt{5c01731}), with Wan's sampler and camera inputs. We omit the default clean sink. Each worker caches its own step's noisy keys and values for all earlier chunks. \ours{} instead reads the latest available encoding of older chunks.

\paragraph{AsyncDiff.}
We split the 30 transformer blocks into $15+15$ or $8+7+7+8$. All GPUs run the full first step and final commit. At intermediate steps the groups run concurrently, each group after the first using its predecessor's output from the previous step. We disable time shifting.

\paragraph{Timing.}
We start with prepared inputs and empty caches and stop at the final commit. After one warm-up, we take the median of three runs per clip. From the second chunk onward, CUDA events track output intervals at the final prediction for both pipelines and at the commit for the other decoders. Both pipelines and AsyncDiff match their respective single-GPU simulations on all eight timing clips.

\paragraph{Transfer.}
We use \href{https://huggingface.co/MIN-Lab/minWM}{minWM Hunyuan~1.5 Action2V DMD} with Euler sampling and camera poses (77 frames, $480\times832$) and \href{https://huggingface.co/junchaoh-cs/SolarWM-H3-33B}{SolarWM-H3-33B} with the corrected stage-2 SGF checkpoint (EMA step 3,900, four-way sequence parallelism, first 73 frames at $768\times1344$). Both run at 16\,fps.

\subsection{Evaluation protocol}\label{app:eval}

\paragraph{Paired comparisons.}
Schedules share inputs, camera paths and noise draws. For transfer we draw a common VBench-I2V subset (seed 42). We average seeds per clip before 5,000 paired bootstrap resamples over clips or inputs unless noted. An asterisk indicates that the paired 95\% bootstrap interval excludes zero before rounding (pointwise percentile method). For both FVD implementations we sample every fifth frame from 0 to 75. We estimate camera poses on 16 frames~\citep{cameractrl,cami2v}.

\paragraph{Single reads.}
We keep the earlier chunks and noise from standard decoding and replace only read $s$ with $\Ps{j}$. We apply Benjamini-Hochberg correction at $q=0.05$ across all 36 combinations of prediction, step and band in \cref{fig:staircase,fig:staircase-full}.

\paragraph{Pixel seam ratio.}
For decoded video (\cref{fig:seam,tab:seam-valid}), we crop 12 pixels per edge and measure mean absolute RGB changes. We divide each boundary change by the mean change at the two neighboring within-chunk VAE group boundaries (four frames per group). We subtract the matched standard ratio to obtain $\Delta R_{\mathrm{pixel}}$.

\paragraph{Frequency bands.}
Radial masks $M_b$ split the spatial Fourier transform $\mathcal F$ at 0.08 and 0.2 cycles per latent pixel. For the transitions in \cref{eq:seam}, we measure
\begin{equation}
R_b=\frac{\operatorname{mean}_{i\in\mathcal{B}}\lVert M_b\odot\mathcal{F}\mathbf{d}_i\rVert_2}{\operatorname{mean}_{i\in\mathcal{I}}\lVert M_b\odot\mathcal{F}\mathbf{d}_i\rVert_2},
\qquad \Delta R_b=R_b-R_{b,\text{standard}}.
\label{eq:seam-band}
\end{equation}
For \cref{fig:bands}a we measure how much each prediction changes before the final step,
\begin{equation}
\rho_b(j)=\frac{\lVert M_b\odot\mathcal{F}(\hxs{S-1}-\hxs{j})\rVert_2^2}{\lVert M_b\odot\mathcal{F}\,\hxs{S-1}\rVert_2^2}.
\label{eq:undecided}
\end{equation}
In \cref{fig:bands}b only the last step reads $\KV_0(\tilde{\mathbf x}_b)$, where we restore one band using
\begin{equation}
\tilde{\mathbf{x}}_b=\mathcal{F}^{-1}\!\left(M_b\odot\mathcal{F}\hxs{3}+(1-M_b)\odot\mathcal{F}\hxs{0}\right).
\label{eq:patch}
\end{equation}

\clearpage
\setlength{\intextsep}{7pt plus 1pt minus 1pt}
\section{Additional Experimental Results}\label{app:results}
\subsection{History reads on Wan}\label{app:reads}

At step 3, even $\Ps{2}$ increases middle- and high-frequency seams. Neither increase is significant when step 2 reads the same prediction (\cref{fig:staircase-full}).

\begin{figure}[!htb]
\centering
\includegraphics[width=0.82\linewidth]{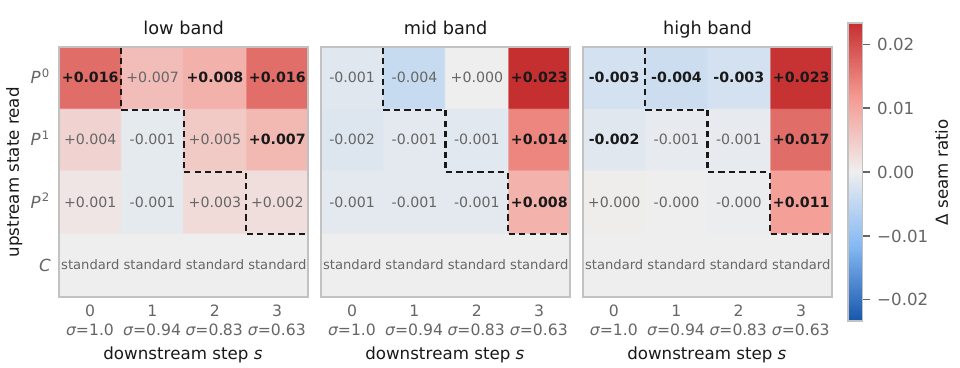}
\caption{Single-read interventions. Each cell shows $\Delta R_b$ when only step $s$ (column) reads the state in the indicated row. Bold marks significant changes after correction. The dashed line separates $j<s$ from $j\ge s$.}
\label{fig:staircase-full}
\end{figure}

\paragraph{History reads at a fixed delay.}
Relative to the shifted noisy control (\cref{tab:refresh}), \ours{} significantly lowers $\Delta R$ by 0.0190 and $\Delta R_{\mathrm{low}}$ by 0.0510. Refreshing only the last read removes 82\% of the excess from freezing $\Ps{0}$. Updating at every step further lowers $\Delta R_{\mathrm{low}}$ by 47\% and brings $\Delta R_{\mathrm{high}}$ closer to zero. Both changes are significant, but the overall difference is inconclusive.

\begin{table}[!htb]\centering
\begingroup\resulttablestyle{4pt}
\begin{tabular*}{\linewidth}{@{\extracolsep{\fill}}lcccccccc@{}}
\toprule
 & \multicolumn{4}{c}{State read at step $s$} & \multicolumn{4}{c}{Excess seam ratio} \\
\cmidrule(lr){2-5}\cmidrule(l){6-9}
Schedule & 0 & 1 & 2 & 3 & $\Delta R$ & $\Delta R_{\mathrm{low}}$ & $\Delta R_{\mathrm{mid}}$ & $\Delta R_{\mathrm{high}}$ \\
\midrule
Standard & $\Cst$ & $\Cst$ & $\Cst$ & $\Cst$ & -- & -- & -- & -- \\
\once{0} & $\Ps{0}$ & $\Ps{0}$ & $\Ps{0}$ & $\Ps{0}$ & +0.0285\appstar & +0.0364\appstar & +0.0261\appstar & +0.0200\appstar \\
Last step only & $\Ps{0}$ & $\Ps{0}$ & $\Ps{0}$ & $\Cst$ & +0.0051\appstar & +0.0347\appstar & \appminus{}0.0026 & \appminus{}0.0084\appstar \\
Last two steps & $\Ps{0}$ & $\Ps{0}$ & $\Ps{2}$ & $\Cst$ & +0.0056\appstar & +0.0317\appstar & \appminus{}0.0022 & \appminus{}0.0056\appstar \\
Shifted noisy & $\raws{1}$ & $\raws{2}$ & $\raws{3}$ & $\Cst$ & +0.0217\appstar & +0.0695\appstar & +0.0066 & +0.0003 \\
\ours{} & $\Ps{0}$ & $\Ps{1}$ & $\Ps{2}$ & $\Cst$ & +0.0027 & +0.0185\appstar & \appminus{}0.0017 & \appminus{}0.0054\appstar \\
\bottomrule
\end{tabular*}
\endgroup
\caption{Wan rerun (H100, 32 clips, base seeds 142--145). All early schedules wait two passes. The shifted control uses the same rules as \ours{} for older chunks and cache construction. The comparison includes re-noising. Asterisks mark significant changes from standard decoding (\cref{app:eval}).}
\label{tab:refresh}
\end{table}

\paragraph{Metric and sampler checks.}\label{app:ode}
\noisystep{} raises both latent and pixel $R$ over standard decoding (\cref{tab:seam-valid}). At equal wait, refreshing reduces seams with both samplers (\cref{tab:ode}), even when $\hxs{j}$ alone may not determine the next state (\cref{prop:det}).

\begin{table}[!htb]\centering
\begin{minipage}[t]{0.36\linewidth}
\vspace{0pt}\captionsetup{type=table}\centering
\begingroup\resulttablestyle{2pt}
\begin{tabular*}{\linewidth}{@{\extracolsep{\fill}}lcc@{}}
\toprule
 & \multicolumn{2}{c}{Seam ratio $R$} \\
\cmidrule(l){2-3}
Decoder & Latent & Pixel \\
\midrule
Ground truth & 0.99 & 1.04 \\
Standard & 1.03 & 1.05 \\
\noisystep{} & 1.06 & 1.09 \\
\noisycommit$^{\dagger}$ & 1.17 & 1.30 \\
\bottomrule
\end{tabular*}\endgroup
\caption{One seed, 32 clips ($^{\dagger}$8 clips).}\label{tab:seam-valid}
\end{minipage}\hfill%
\begin{minipage}[t]{0.60\linewidth}
\vspace{0pt}\captionsetup{type=table}\centering
\begingroup\resulttablestyle{2pt}
\begin{tabular*}{\linewidth}{@{\extracolsep{\fill}}lccccc@{}}
\toprule
& & \multicolumn{2}{c}{Re-noising} & \multicolumn{2}{c}{Deterministic} \\
\cmidrule(lr){3-4}\cmidrule(l){5-6}
Schedule & Wait & $\Delta R$ & $\Delta R_{\mathrm{low}}$ & $\Delta R$ & $\Delta R_{\mathrm{low}}$ \\
\midrule
\ours{} & 2 & +0.003 & +0.020 & +0.000 & +0.008 \\
\withoffset{1} & 3 & +0.000 & +0.006 & \appminus{}0.000 & \appminus{}0.004 \\
\once{0} & 2 & +0.029 & +0.038 & +0.021 & +0.027 \\
\noisystep{} & 1 & +0.028 & +0.101 & +0.029 & +0.088 \\
\bottomrule
\end{tabular*}\endgroup
\caption{Excess over each sampler's standard decoding.}\label{tab:ode}
\end{minipage}
\end{table}

\clearpage
\setlength{\intextsep}{12pt plus 1pt minus 1pt}
\setlength{\parskip}{5pt plus 1pt minus 1pt}
\titlespacing*{\subsection}{0pt}{13pt}{5pt}
\captionsetup[table]{skip=4pt}
\subsection{Waiting time and video length}\label{app:timing}
Raising $m$ from 0 to 1 reduces low-frequency excess at the cost of speed (\cref{tab:offset}). At $m=0$, equal pass times and zero communication cost give an ideal speedup of $5K/[5+2(K-1)]\to 2.5$ as the number of chunks $K$ grows (\cref{eq:wait}). Measured speedup also rises with length (\cref{tab:length}).

\begin{table}[!htb]\centering
\begin{minipage}[t]{0.49\linewidth}
\vspace{0pt}\captionsetup{type=table}\centering
\begingroup\resulttablestyle{2pt}\renewcommand{\arraystretch}{1.04}
\begin{tabular*}{\linewidth}{@{\extracolsep{\fill}}cccccc@{}}
\toprule
$m$ & $\Delta R$ & $\Delta R_{\mathrm{low}}$ & \shortstack{Latency\\(s)} & Speedup & \shortstack{Chunk\\(ms)} \\
\midrule
0 & +0.003 & +0.020 & \textbf{1.97} & \textbf{1.93\texttimes} & \textbf{238} \\
1 & \textbf{+0.000} & \textbf{+0.006} & 2.60 & 1.46\texttimes & 344 \\
\bottomrule
\end{tabular*}\endgroup
\caption{Offset ablation on four H800s, 81 frames.}\label{tab:offset}
\end{minipage}\hfill%
\begin{minipage}[t]{0.47\linewidth}
\vspace{0pt}\captionsetup{type=table}\centering
\begingroup\resulttablestyle{2pt}\renewcommand{\arraystretch}{1.04}
\begin{tabular*}{\linewidth}{@{\extracolsep{\fill}}lcccc@{}}
\toprule
\shortstack[l]{Frames\\(chunks)} & \shortstack{81\\(7)} & \shortstack{117\\(10)} & \shortstack{237\\(20)} & \shortstack{477\\(40)} \\
\midrule
Measured speedup & 1.96\texttimes & 2.06\texttimes & 2.20\texttimes & 2.26\texttimes \\
Ideal upper bound & 2.06\texttimes & 2.17\texttimes & 2.33\texttimes & 2.41\texttimes \\
\bottomrule
\end{tabular*}\endgroup
\caption{Four vs.\ one H100 (8, 4, 8 and 4 clips).}\label{tab:length}
\end{minipage}
\end{table}

\subsection{Engineering optimizations}\label{app:profile}
Pipelining alone gives a $1.93\times$ speedup on Wan (\cref{tab:bench}). In a separate profiling run, combining \ours{} with incremental KV updates and cross-layer caching yields $3.26\times$ over single-GPU standard decoding without these optimizations (\cref{tab:profile}). The additional gains come from reducing the cost per forward pass, which the bound in \cref{tab:length} holds fixed.

\begin{table}[!htb]
\centering
\begingroup\resulttablestyle{3pt}
\begin{tabular*}{\linewidth}{@{\extracolsep{\fill}}llcc@{}}
\toprule
 & & \multicolumn{2}{c}{Denoising speedup} \\
\cmidrule(l){3-4}
Change & Implementation & Incremental & Cumulative \\
\midrule
\multicolumn{4}{@{}l}{\emph{Scheduling only (\cref{tab:bench})}}\\
Standard & Complete each chunk on one GPU & -- & 1.00\texttimes \\
\ours{} & Overlap adjacent chunks on four GPUs & 1.93\texttimes & 1.93\texttimes \\
\midrule
\multicolumn{4}{@{}l}{\emph{Engineering optimizations (separate profiling run)}}\\
Host-side indexing & Keep KV cache indices on the CPU & 1.03\texttimes & 2.03\texttimes \\
Incremental KV writes & Copy only KV entries that have changed & 1.01\texttimes & 2.05\texttimes \\
Camera transforms & Reuse camera transforms across layers & 1.36\texttimes & 2.80\texttimes \\
Rotary grid & Reuse the rotary grid across layers & 1.17\texttimes & \textbf{3.26\texttimes} \\
\bottomrule
\end{tabular*}\endgroup
\caption{Median speedups on eight 81-frame Wan clips (\cref{app:impl}). Cumulative speedup uses the single-GPU standard baseline from the same run. Incremental speedup compares successive configurations within a run. Host-side indexing is measured against a fresh four-GPU \ours{} baseline.}
\label{tab:profile}
\end{table}

\clearpage
\subsection{Additional video metrics on Wan}\label{app:quality}
Both FVD implementations give the same ranking (\cref{tab:fvd}). Relative to standard decoding, \ours{} lowers both FVD scores, while neither change for \noisystep{} is significant (200 paired bootstrap resamples). The flicker score alone would favor \noisystep{} over \ours{}.

\begin{table}[!htb]\centering
\begingroup\resulttablestyle{4pt}\renewcommand{\arraystretch}{1.04}
\begin{tabular*}{\linewidth}{@{\extracolsep{\fill}}lcccccc@{}}
\toprule
& & \multicolumn{2}{c}{AsyncDiff} & & & \\
\cmidrule(lr){3-4}
Metric & Standard & $N{=}2$ & $N{=}4$ & \noisystep{} & \ours{} & \withoffset{1} \\
\midrule
Background consistency & 0.93 & 0.76 & 0.76 & 0.94 & 0.93 & 0.93 \\
Dynamic degree & 0.98 & 1.00 & 1.00 & 0.98 & 0.98 & 0.99 \\
Temporal flickering & 0.93 & 0.85 & 0.85 & 0.94 & 0.93 & 0.93 \\
\midrule
FVD (StyleGAN-V) & 43.1 & 6494.5 & 9901.2 & 48.0 & \textbf{38.3} & 40.0 \\
FVD (VideoGPT) & 54.2 & 6480.7 & 9702.7 & 56.8 & \textbf{46.3} & 49.8 \\
\bottomrule
\end{tabular*}\endgroup
\caption{Additional VBench-I2V scores and FVD. The last three columns report VBench means reconstructed from the standard scores and paired differences, rounded to two decimals. For \noisystep{}, these three VBench scores use the original run. The six in \cref{tab:bench} use the recalibrated evaluation.}\label{tab:vbench-full}\label{tab:fvd}
\end{table}

\subsection{Paired comparisons across models}\label{app:transfer}
\ours{} lowers $R$ relative to \noisystep{} on 64/64 SolarWM-H3 and 57/64 Hunyuan inputs (mean differences $-0.1305$ and $-0.1124$). Mean absolute boundary changes also fall on both. For \ours{}, excess over standard decoding is significant only on SolarWM-H3 (\cref{tab:cross-model-vbench}).

\subsection{History refresh on Hunyuan 1.5}\label{app:hy}
Here we use the minWM Action2V ODE checkpoint on a separate set of 64 clips. \ours{} gives the lowest mean $\Delta R$ among early schedules. Excess over standard decoding remains significant with re-noising (\cref{tab:hy-rollout}). At equal wait, refreshing reduces seams in every band, though low-frequency excess persists under both samplers (\cref{tab:hy-bands}).

\begin{table}[!htb]\centering
\begin{minipage}[t]{0.36\linewidth}
\vspace{0pt}\captionsetup{type=table}
\centering
\begingroup
\resulttablestyle{3pt}\renewcommand{\arraystretch}{1.04}
\begin{tabular*}{\linewidth}{@{\extracolsep{\fill}}lcc@{}}
\toprule
 & \multicolumn{2}{c}{Excess seam ratio $\Delta R$} \\
\cmidrule(l){2-3}
Schedule & Euler & Re-noising \\
\midrule
\ours{} & \textbf{+0.0106} & \textbf{+0.0218}\appstar \\
\once{0} & +0.0889\appstar & +0.1547\appstar \\
\noisystep{} & +0.1577\appstar & +0.0846\appstar \\
\bottomrule
\end{tabular*}
\endgroup
\caption{Full rollouts relative to standard decoding (seed 42).}
\label{tab:hy-rollout}
\end{minipage}\hfill%
\begin{minipage}[t]{0.60\linewidth}
\vspace{0pt}\captionsetup{type=table}
\centering
\begingroup
\resulttablestyle{2pt}\renewcommand{\arraystretch}{1.04}
\begin{tabular*}{\linewidth}{@{\extracolsep{\fill}}lcccccc@{}}
\toprule
 & \multicolumn{3}{c}{Euler} & \multicolumn{3}{c}{Re-noising} \\
\cmidrule(lr){2-4}\cmidrule(l){5-7}
Band & Step 2 & Step 3 & Diff. & Step 2 & Step 3 & Diff. \\
\midrule
Low & 0.0000 & 0.0581 & +0.0581\appstar & 0.0088 & 0.0720 & +0.0632\appstar \\
Mid & 0.0043 & 0.0165 & +0.0122\appstar & 0.0048 & 0.0439 & +0.0390\appstar \\
High & 0.0042 & 0.0108 & +0.0065\appstar & 0.0020 & 0.0371 & +0.0351\appstar \\
\bottomrule
\end{tabular*}
\endgroup
\caption{Local $\Delta R_b$ for a single read of $\Ps{2}$ (seeds 42 and 43). Diff.\ is step 3 minus step 2, computed before rounding.}
\label{tab:hy-local}
\end{minipage}
\end{table}

With earlier chunks fixed and motion normalized within the receiving chunk, reading $\Ps{2}$ at step 3 instead of step 2 raises $\Delta R_b$ in every band (\cref{tab:hy-local}). Concatenating intervened chunks changes both boundary frames. Only the middle and high bands under re-noising still show significant increases. Under Euler sampling, the high-band effect reverses.

\begin{table}[!htb]
\centering
\begingroup
\resulttablestyle{4pt}\renewcommand{\arraystretch}{1.04}
\begin{tabular*}{\linewidth}{@{\extracolsep{\fill}}lcccccc@{}}
\toprule
 & \multicolumn{3}{c}{Euler} & \multicolumn{3}{c}{Re-noising} \\
\cmidrule(lr){2-4}\cmidrule(l){5-7}
Band & \once{0} & \ours{} & Diff. & \once{0} & \ours{} & Diff. \\
\midrule
Low & +0.1281\appstar & +0.0276\appstar & \appminus{}0.1005\appstar & +0.1910\appstar & +0.0539\appstar & \appminus{}0.1371\appstar \\
Mid & +0.0916\appstar & +0.0088 & \appminus{}0.0828\appstar & +0.1878\appstar & +0.0160\appstar & \appminus{}0.1718\appstar \\
High & +0.0439\appstar & +0.0034 & \appminus{}0.0404\appstar & +0.1018\appstar & +0.0019 & \appminus{}0.0999\appstar \\
\bottomrule
\end{tabular*}
\endgroup
\caption{Band-wise $\Delta R_b$ at equal wait (seeds 42--45). Diff.\ is \ours{} minus \once{0}.}
\label{tab:hy-bands}
\end{table}
\clearpage
\endgroup
% Proofs referenced in Section 4. The notation for the producer follows Section 3.
\providecommand{\hy}[1]{\hat{\mathbf{y}}_0^{#1}}
\providecommand{\y}{\mathbf{y}}
\providecommand{\E}{\mathbb{E}}
\providecommand{\Enc}{\mathrm{Enc}}
\providecommand{\snr}{\mathrm{snr}}

\makeatletter
\@ifundefined{assumption}{\theoremstyle{plain}\newtheorem{assumption}{Assumption}}{}
\makeatother
\begingroup
\setstretch{1.0}
\setlength{\parskip}{4pt plus 1pt minus 1pt}
\setlength{\abovedisplayskip}{7pt plus 2pt minus 2pt}
\setlength{\belowdisplayskip}{7pt plus 2pt minus 2pt}

\section{Theoretical Analysis and Proofs}
\label{app:theory}

Chunk $k$ produces the history that chunk $k{+}1$ reads. We first derive how an individual read affects the receiving chunk. We then ask what the producer's prediction retains and when reading it early incurs little error.

\subsection{How a change in history reaches the output}
\label{app:decomp}

Fix the initial latent and noise of the consumer (chunk $k{+}1$) and all conditioning except the context $\kappa_s$ from the producer (chunk $k$). Write
\begin{equation}
\hy{s}=F_s(\y_s,\kappa_s),\qquad
\y_{s+1}=\alpha_s\hy{s}+\beta_s\y_s+\sigma_s\boldsymbol{\eta}_s
\quad(s<S-1).
\label{eq:app-consumer}
\end{equation}
For re-noising, $(\alpha_s,\beta_s,\sigma_s)=(1-t_{s+1},0,t_{s+1})$. For the deterministic update, these coefficients are $(1-t_{s+1}/t_s,t_{s+1}/t_s,0)$. The final prediction is $O(\kappa)=\hy{S-1}$, where $\kappa=(\kappa_0,\ldots,\kappa_{S-1})$. Standard decoding uses $\kappa_s=\Cst$ throughout. A schedule $\pol$ changes this to $\kappa'_s=\pol(s)$, with $\boldsymbol{\delta}_s=\kappa'_s-\kappa_s$.

Let $H_s$ denote the output using the first $s$ reads of $\kappa'$ and the remaining reads of $\kappa$. Then
\begin{equation}
\mathbf D=O(\kappa')-O(\kappa)=\sum_{s=0}^{S-1}(H_{s+1}-H_s).
\label{eq:app-telescope}
\end{equation}
Each term changes one read on a trajectory that already includes the preceding changes. Adding separate interventions on the standard trajectory need not reproduce a full rollout.

\begin{assumption}[Local smoothness]\label{as:smooth}
Each $F_s$ is twice continuously differentiable in its state and context on an open set containing the trajectories induced by $\kappa+\tau\boldsymbol{\delta}$ for $0\le\tau\le1$.
\end{assumption}

\begin{proposition}[Propagation and remainder]\label{prop:decomp}
Under Assumption~\ref{as:smooth}, let $\mathbf J_s=\partial_\kappa F_s$ and $\mathbf G_s=\partial_{\y} F_s$ denote the context and state Jacobians along the standard trajectory. Then
\begin{equation}
\mathbf D=\sum_{s=0}^{S-1}\mathbf T_s\mathbf J_s\boldsymbol{\delta}_s+\mathbf r,\qquad
\|\mathbf r\|\le \tfrac12\sup_{0\le\tau\le1}\|D^2O(\kappa+\tau\boldsymbol{\delta})\|\,
\sum_s\|\boldsymbol{\delta}_s\|^2.
\label{eq:app-first}
\end{equation}
The final step has $\mathbf T_{S-1}=\mathbf I$. For $s<S-1$,
\begin{equation}
\mathbf T_s=\mathbf G_{S-1}
\left[\prod_{r=s+1}^{S-2}(\alpha_r\mathbf G_r+\beta_r\mathbf I)\right]\alpha_s,
\label{eq:app-propagation}
\end{equation}
where larger indices stand to the left and an empty product is the identity.
\end{proposition}
\begin{proof}
Changing only $\kappa_s$ leaves $\y_s$ fixed, so $d\hy{s}=\mathbf J_s\,d\kappa_s$. At the last step this is the output change. Otherwise $d\y_{s+1}=\alpha_s\,d\hy{s}$. Each subsequent update gives $d\y_{r+1}=(\alpha_r\mathbf G_r+\beta_r\mathbf I)d\y_r$. Multiplying these factors through the last prediction gives $\partial_{\kappa_s}O=\mathbf T_s\mathbf J_s$.

Set $\Phi(\tau)=O(\kappa+\tau\boldsymbol{\delta})$. The chain rule gives $\Phi'(0)=\sum_s\mathbf T_s\mathbf J_s\boldsymbol{\delta}_s$, proving \cref{prop:cost}. Taylor's formula gives
\[
\mathbf r=\int_0^1(1-\tau)D^2O(\kappa+\tau\boldsymbol{\delta})[\boldsymbol{\delta},\boldsymbol{\delta}]\,d\tau.
\]
Using the product norm $\|\boldsymbol{\delta}\|^2=\sum_s\|\boldsymbol{\delta}_s\|^2$ gives the stated bound.
\end{proof}

Under \ours{}, the final read equals $\Cst$. Its direct contribution is zero, but earlier changes can still propagate to the output. Thus \cref{prop:cost} describes a local response with earlier chunks and noise fixed.

\clearpage
\subsection{What a clean prediction retains}
\label{app:sufficiency}

Fix the producer's conditioning. For $j<S-1$, let $\mathcal F_j$ be the $\sigma$-algebra generated by all noise draws through prediction $\hxs{j}$ and let $\mathcal U_j$ collect all later states and predictions, starting at $\x_{t_{j+1}}$.

\begin{assumption}[Fresh noise]\label{as:fresh}
In \cref{eq:denoise}, the initial noise and all re-noising draws are independent. The conditioning stays fixed throughout the producer's trajectory.
\end{assumption}

\begin{proposition}[Sufficiency under re-noising]\label{prop:suff}
Under Assumption~\ref{as:fresh}, the clean predictions form a Markov chain. Given $\hxs{j}$, the producer's future is conditionally independent of its history,
\begin{equation}
\mathcal U_j\ \perp\!\!\!\perp\ \mathcal F_j\mid\hxs{j}.
\label{eq:app-suff}
\end{equation}
\end{proposition}
\begin{proof}
The remaining noise $W_j=(\boldsymbol\epsilon_j,\ldots,\boldsymbol\epsilon_{S-2})$ is independent of $\mathcal F_j$. Unrolling \cref{eq:denoise} gives $\mathcal U_j=\Gamma_j(\hxs{j},W_j)$. Its conditional law given $\mathcal F_j$ therefore depends only on $\hxs{j}$. Taking just the next prediction gives the Markov property.
\end{proof}

This sufficiency concerns the producer's own future. Whether $\Ps{j}=\KV_0(\hxs{j})$ preserves what the consumer needs is a separate empirical question.

\begin{proposition}[Deterministic sampling]\label{prop:det}
When the producer reuses its predicted noise, the pair $(\hxs{j},\hat{\boldsymbol{\epsilon}}^j)$ determines $\mathcal U_j$. The conditional independence in \cref{eq:app-suff} holds exactly when $\mathcal U_j$ is almost surely a function of $\hxs{j}$ alone.
\end{proposition}
\begin{proof}
The deterministic update is
\[
\hat{\boldsymbol{\epsilon}}^j=\frac{\x_{t_j}-(1-t_j)\hxs{j}}{t_j},
\qquad
\x_{t_{j+1}}=(1-t_{j+1})\hxs{j}+t_{j+1}\hat{\boldsymbol{\epsilon}}^j.
\]
All later states follow from $\x_{t_{j+1}}$. Thus $\mathcal U_j$ is $\mathcal F_j$-measurable, and its conditional law given $\mathcal F_j$ is a point mass. The same law given $\hxs{j}$ is that point mass precisely when $\hxs{j}$ determines $\mathcal U_j$ almost surely.
\end{proof}

For example, at $t_0=1$ the posterior mean is constant under fixed conditioning, yet the next deterministic state still depends on the initial noise.

\subsection{From frequency bands to seams}\label{app:bands}
For a single read of $\Ps{j}$, set $\mathbf e=\hxs{j}-\hxs{S-1}$. With a locally smooth encoder the first-order output change is $\mathbf L=\mathbf T_s\mathbf u$, where $\mathbf u=\mathbf J_s D\KV_0(\hxs{S-1})\mathbf e$. Let $\Pi_b$ project onto band $b$ in \cref{app:eval} and $\mathbf T_s^{bb'}=\Pi_b\mathbf T_s\Pi_{b'}$.
\begin{proposition}[Band decomposition]\label{prop:band}
For each output band $b$,
\begin{equation}
\left|\|\Pi_b\mathbf L\|-\|\mathbf T_s^{bb}\Pi_b\mathbf u\|\right|
\le\sum_{b'\ne b}\|\mathbf T_s^{bb'}\|\,\|\Pi_{b'}\mathbf u\|.
\label{eq:app-band}
\end{equation}
\end{proposition}
\begin{proof}
Insert $\sum_{b'}\Pi_{b'}=\mathbf I$ before $\mathbf T_s$ acts on $\mathbf u$. Separate the $b'=b$ term and apply the reverse triangle inequality and the operator norm bound.
\end{proof}

At the final read $\mathbf T_{S-1}=\mathbf I$, so cross-band responses in \cref{fig:bands}b arise in the encoder or receiving denoiser. Equal latent errors can also affect different frames. A uniform shift throughout the chunk changes the incoming transition but preserves all within-chunk differences, while an interior perturbation leaves that boundary intact. We therefore measure $\Delta R_b$ directly.

\clearpage
\subsection{When do spatial frequencies settle?}
\label{app:lg}
A linear-Gaussian model lets us separate the producer's residual change from the consumer's response. We use fresh re-noising with independent standard Gaussian draws as in \cref{eq:denoise}.

\begin{assumption}[Gaussian coefficients]\label{as:lg}
In a real Fourier basis, each producer-consumer pair $(x_\omega,y_\omega)$ is centered Gaussian with common variance $\lambda_\omega>0$ and correlation $r_\omega\in[0,1)$. Pairs are independent across coefficients. Both chunks use the same schedule, the context is the producer coefficient itself, and denoisers act independently on each coefficient.
\end{assumption}

Suppress $\omega$ and set $a_s=1-t_s$, $\snr_s=a_s^2\lambda/t_s^2$ and $h_s=\snr_s/(1+\snr_s)$. The producer predicts $\hat x^s=k_s x_{t_s}$. Its retention $c_s=a_sk_s$ is the multiplier on the preceding clean prediction. We consider the posterior mean and the positive linear flow map that matches the clean marginal,
\begin{equation}
\begin{aligned}
\text{Posterior mean}\quad & k_s=\frac{a_s\lambda}{a_s^2\lambda+t_s^2}, && c_s=h_s,\\
\text{Flow map}\quad & k_s=\sqrt{\frac{\lambda}{a_s^2\lambda+t_s^2}}, && c_s=\sqrt{h_s}.
\end{aligned}
\label{eq:app-denoisers}
\end{equation}
Given $x=\kappa_s$, the conditional mean of $y$ is $r\kappa_s$ and its variance is $\tilde\lambda=\lambda(1-r^2)$. Using tildes for coefficients evaluated at $\tilde\lambda$, the consumer predicts $\hat y^s=r\kappa_s+\tilde k_s(y_s-a_sr\kappa_s)$.

\begin{proposition}[Closed forms]\label{prop:lg}
Under Assumption~\ref{as:lg}, the following statements hold.

\emph{(a) Response.} For either denoiser the decomposition is exact,
\begin{equation}
D=\sum_s T(s)\,g(s)\,(\kappa'_s-\kappa_s),\qquad
T(s)=\prod_{i>s}\tilde c_i,\qquad g(s)=r(1-\tilde c_s).
\label{eq:app-lg-Tg}
\end{equation}

\emph{(b) Residual change.} For the flow map, the normalized expected residual is
\begin{equation}
\rho(j)=\frac{\E[(\hat x^{S-1}-\hat x^j)^2]}{\lambda}
=2\left(1-\prod_{i>j}\sqrt{h_i}\right)
\le 2\sum_{i>j}\frac{1}{1+\snr_i}.
\label{eq:app-lg-rho}
\end{equation}
A single read of $\hat x^j$ at step $s$ then gives $\E[D(s,j)^2]=\lambda T(s)^2g(s)^2\rho(j)$.

\emph{(c) Frequency ordering.} For the flow map, $\rho(j)$ decreases with $\lambda$ for $j<S-1$ and is non-increasing in $j$. Under the power law $\lambda_\omega=\lambda_0|\omega|^{-\beta}$ for $|\omega|>0$ and $\beta>0$, lower frequencies therefore have less relative energy left to change at a fixed step.
\end{proposition}
\begin{proof}
Let $\epsilon_{-1}$ and $\eta_{-1}$ denote the initial standard Gaussian draws. Re-noising gives $\hat y^s=\tilde c_s\hat y^{s-1}+\tilde k_s t_s\eta_{s-1}+g(s)\kappa_s$, with the first term absent at $s=0$. Subtracting runs with common noise and unrolling proves (a). For the flow map, $\hat x^0=\sqrt{\lambda}\epsilon_{-1}$ and $\hat x^j=c_j\hat x^{j-1}+k_jt_j\epsilon_{j-1}$ for $j>0$, with independent innovations of variance $\lambda(1-c_j^2)$. Thus $\operatorname{Var}(\hat x^j)=\lambda$ by induction and $\operatorname{Cov}(\hat x^{S-1},\hat x^j)=\lambda\prod_{i>j}c_i$. Expanding the squared difference proves (b), using $1-\prod c_i\le\sum(1-c_i)\le\sum(1-h_i)$. Each factor $\sqrt{h_i}$ for $i>j$ increases with $\lambda$ and lies in $(0,1)$. Increasing $j$ removes a factor, proving (c).
\end{proof}

The empirical $\rho_b$ in \cref{eq:undecided} normalizes each prediction separately. For the ratio of expected energies in \cref{eq:app-lg-rho}, the band average instead weights each $\rho_\omega(j)$ by $\lambda_\omega$. The ordering in part~(c) depends on the flow map. At $t_0=1$ the posterior mean vanishes, giving the same normalized initial change at every frequency.

\clearpage
\subsection{Aligned reads and the choice of offset}
\label{app:alignment}

With the flow map, a high signal-to-noise ratio at the next step leaves little for the producer to change. At low signal-to-noise ratios, the consumer retains little of its current prediction.
\begin{proposition}[Aligned read]\label{prop:aligned}
Under Assumption~\ref{as:lg} with the flow map, let $s<S-1$, $n_s=S-1-s$ and $\mathfrak c(s)=\E[D(s,s)^2]/\lambda$. Then
\begin{equation}
\mathfrak c(s)\le r^2(1-\tilde c_s)^2
\min\!\left\{\frac{8}{27},\,2\snr_{s+1},\,\frac{2n_s}{\snr_{s+1}}\right\}.
\label{eq:app-aligned}
\end{equation}
\end{proposition}
\begin{proof}
Let $p=\prod_{i>s}c_i$ and $\tilde p=\prod_{i>s}\tilde c_i$. Since $\tilde\lambda\le\lambda$ and retention grows with variance, $\tilde p\le p$. By \cref{prop:lg},
\[
\mathfrak c(s)=2\tilde p^{\,2}r^2(1-\tilde c_s)^2(1-p).
\]
First, $2p^2(1-p)$ is at most $8/27$, attained at $p=2/3$. Second, $\tilde p^{\,2}\le p^2\le h_{s+1}\le\snr_{s+1}$. Finally, since $\snr_i$ increases with $i$, \cref{eq:app-lg-rho} gives $2(1-p)\le2n_s/\snr_{s+1}$. Combining these bounds proves the claim.
\end{proof}

\begin{proposition}[Offset]\label{prop:offset}
Under the assumptions of \cref{prop:aligned}, let $D_m$ be the change in the final consumer coefficient when step $s$ reads prediction $\max(s,m)$. Its root mean squared change satisfies
\begin{equation}
\big(\E[D_m^2]\big)^{1/2}\le
A(m)=\sqrt{\lambda}\sum_{s=0}^{S-2}T(s)\,g(s)\sqrt{\rho(\max(s,m))}.
\label{eq:app-offset}
\end{equation}
The upper bound $A(m)$ is non-increasing in $m$.
\end{proposition}
\begin{proof}
By \cref{prop:lg}(a,b), the $L^2$ norm of each term is $\sqrt{\lambda}\,T(s)g(s)\sqrt{\rho(\max(s,m))}$. The last term vanishes. Apply the triangle inequality and use part~(c) with nonnegative weights.
\end{proof}

The bound fixes older history and concerns one frequency. Choosing $m$ requires full rollouts (\cref{tab:offset}).

\subsection{When later steps amplify an error}\label{app:lockin}
Consider a two-step posterior-mean denoiser with outcomes $\pm\mu$, prior odds $\exp(2\gamma\kappa)$ in favor of $+\mu$, and noise levels $1$ and $t\in(0,1)$. Let $\Lambda=(1-t)^2\mu^2/t^2$ and $\mu,\gamma>0$.
\begin{proposition}[Amplification]\label{prop:lockin}
With fresh noise $\eta\sim\mathcal N(0,1)$, the propagation factor $T(0)=\partial\hat y^1/\partial\hat y^0$ can exceed one when $\Lambda>1$. Specifically,
\begin{equation}
\hat y^1=\mu\tanh u,\qquad
u=\Lambda\tanh(\gamma\kappa_0)+\sqrt{\Lambda}\,\eta+\gamma\kappa_1,\qquad
T(0)=\Lambda\operatorname{sech}^2 u.
\label{eq:app-modes}
\end{equation}
\end{proposition}
\begin{proof}
The first prediction is $\hat y^0=\mu\tanh(\gamma\kappa_0)$. For $y_t=(1-t)\hat y^0+t\eta$, the Gaussian likelihood adds $2(1-t)\mu y_t/t^2$ to the prior log odds $2\gamma\kappa_1$. Taking the posterior mean and differentiating gives \cref{eq:app-modes}. At $u=0$, $T(0)=\Lambda$. By continuity, $T(0)>1$ on a neighborhood of zero whenever $\Lambda>1$.
\end{proof}
\endgroup

\clearpage
\section{Additional Qualitative Results}
\label{app:additional-results}

Compare the two frames within each row. Insets enlarge the same region across the boundary. Labels give the pixel seam ratio $R_{\rm pixel}$ (\cref{tab:seam-valid}). \Cref{fig:seam} reports the difference from standard decoding at that boundary.

\begingroup
\setlength{\parfillskip}{0pt plus 1fil}
\newcommand{\seamexample}[4]{%
\noindent\begin{minipage}{\linewidth}
\centering
\captionsetup{type=figure,width=0.94\linewidth,skip=4pt}
\includegraphics[width=#1\linewidth]{figures/#2.pdf}
\caption{#4}\label{fig:seam-#3}
\end{minipage}\par}
\vfill
\seamexample{0.77}{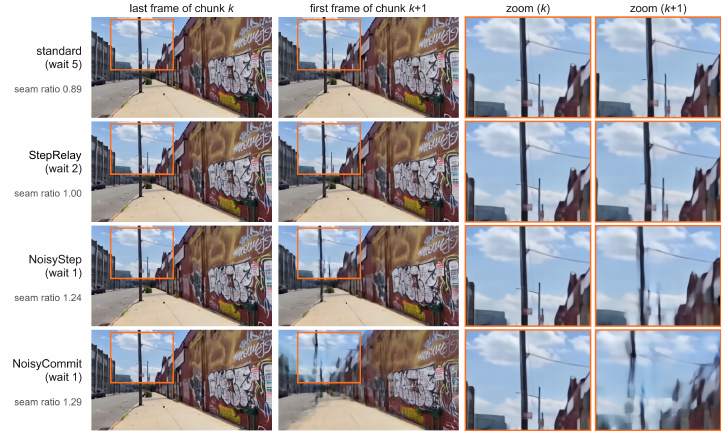}{pole}{{\bfseries Utility pole.} The distant pole doubles under \noisystep{}. The foreground pole breaks just below the wire under \noisycommit{}.}
\vfill
\seamexample{0.77}{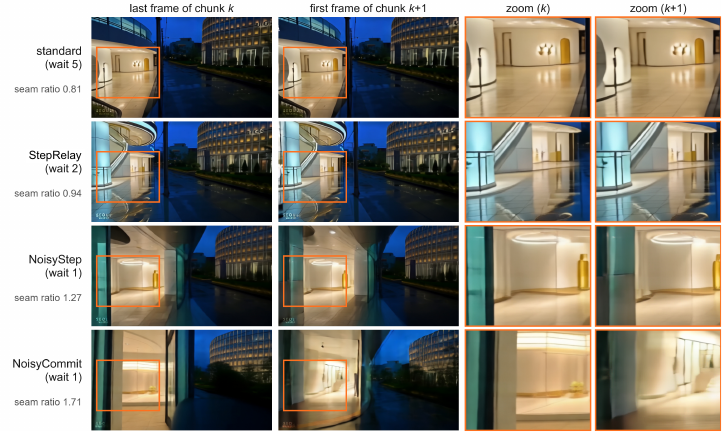}{entrance}{{\bfseries Storefront.} A line appears across the blue-green panel under \noisystep{}. Under \noisycommit{}, tall illuminated panels replace a plain wall in a single frame. The wall lights and railing retain their shapes under standard decoding and \ours{}, respectively.}
\clearpage
\seamexample{0.95}{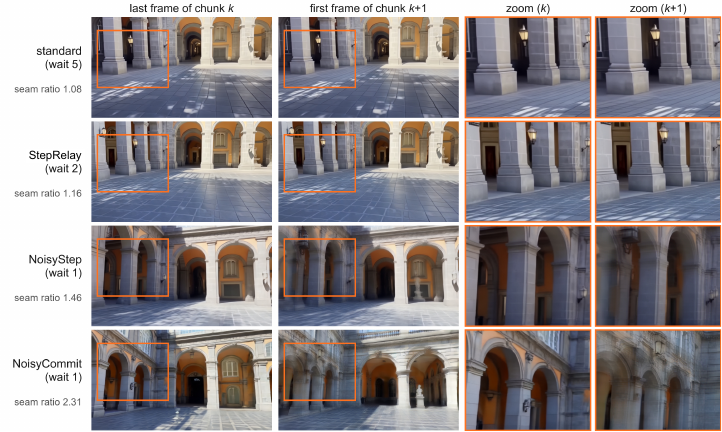}{courtyard}{{\bfseries Courtyard.} The edges of the columns blur where they meet the arches under \noisystep{}. Several outlines trace each arch under \noisycommit{}. In the first two rows, even the narrow bands around the column bases remain visible across the boundary.}
\vfill
\seamexample{0.95}{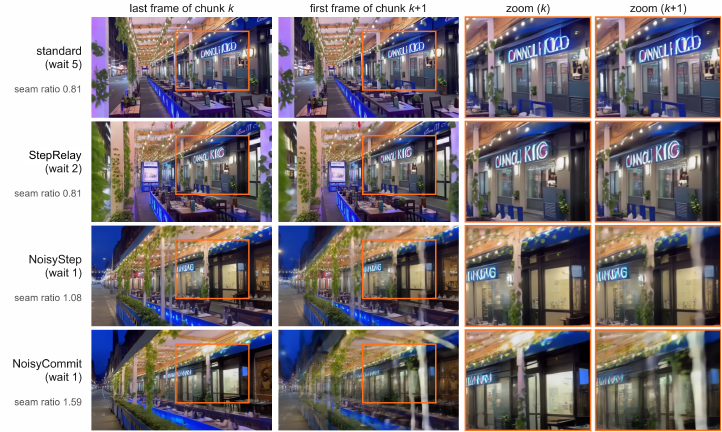}{cafe}{{\bfseries Caf\'e at night.} A faint second outline of the canopy post appears under \noisystep{}. Its pixel seam ratio is close to one ($1.08$), yet it exceeds the standard decoder's ratio at the same boundary ($0.81$) by $0.27$.}
\endgroup

\end{document}